\documentclass[10pt,twocolumn,a4paper]{article}
\usepackage{ijcas-manuscript}

\begin{document}

\twocolumn[{%
\begin{center}
{\LARGE\bfseries Keeping Features in View: Interval-Certified\\[2pt] Visibility and Convergence of Hybrid Visual Servoing\\[2pt] Under Sampled-Data Control\par}
\vspace{10pt}
{\large A. H. Abdul Hafez$^{*}$ and Saed Alqaraleh\par}
\vspace{10pt}
\end{center}
\noindent\textbf{Abstract:}
Hybrid visual servoing blends an image-point error with a pose error so that the features stay in view while the camera follows a direct path. The blending weight is usually tuned by hand, and its effect on visibility between controller updates is rarely verified. This paper analyzes a scalar-weighted hybrid law and certifies prescribed weight schedules under sampled-data execution, assuming exact pose feedback unless stated. On a standard four-point benchmark, interval methods verify a connected branch of undesired, exponentially stable equilibria for squared image-to-pose weight ratios from about 9,615 to 10,000, so a positive pose weight alone does not ensure convergence. For a 20 ms hold of the pose-chart velocity, interval propagation then proves that a three-phase schedule with ratios 50, 0 and 25 keeps every feature strictly inside the image throughout each hold and enters a contracting terminal ball within 4.08 s. The proof covers small initial pose sets around ten starts placed 0.002 normalized units from the image border. The same method certifies a choice among weight routes at the first update and transfers to a planar target, where all 12 attempted routes certify from four starts. Under bounded additive pose-estimation error, the terminal ball remains invariant with an ultimate bound of 12.5 times the error norm. In simulations with a held camera twist, pixel noise, estimated pose and latency, the certified weight sequences kept every feature in view from all starts, whereas pose-based, 2.5D and switched baselines lost features from the border starts.

\vspace{12pt}
}]

{\renewcommand{\thefootnote}{}\footnotetext{\hspace{-1.6em}\small
A. H. Abdul Hafez is with the Department of Computer Science, College of Computer Sciences and Information Technology, King Faisal University, Al-Ahsa, Saudi Arabia (e-mail: aabdulhafiz@kfu.edu.sa). Saed Alqaraleh is with the Department of Data Science and Artificial Intelligence, College of Information Technology, Mutah University, Karak, Jordan.\\
$^{*}$Corresponding author.}}

\section{Introduction}
\label{sec:intro}
Visual servoing controls a robot from camera measurements. Image-based visual servoing (IBVS) regulates image features directly and tends to keep them in view, but it can converge to local minima of the image error and can drive the camera along long Cartesian paths. Position-based visual servoing (PBVS) follows a direct path in pose space but may lose the features from the field of view~\cite{chaumette1998,chaumette2006}. Losing a feature usually ends the task, so visibility is a hard constraint in practice.

Hybrid schemes combine the two errors. They decouple the degrees of freedom~\cite{malis1999,corke2001}, switch between controllers~\cite{gans2007}, or blend the image and pose errors in one weighted objective~\cite{kermorgant2011vis,kermorgant2014,hafez2014}. In the weighted family, the blending weight is normally chosen by hand, and the available stability arguments are local. Moreover, a controller runs at a finite rate and holds each command between updates, an effect addressed by sampled-data barrier methods~\cite{breeden2022,zhang2022interval,tan2025zero}. For the weighted hybrid controller, the question is which prescribed weight schedules admit a verified visibility and convergence certificate under the declared hold model.

This paper studies a scalar-weighted hybrid law and asks three questions. Can a positive pose weight coexist with an undesired stable equilibrium? Which weights satisfy visibility and descent conditions at a given state? Can visibility be guaranteed throughout each held update for a prescribed choice of weights? The contributions are:
\begin{enumerate}\setlength{\itemsep}{1pt}
\item a perturbation result showing that a nondegenerate local minimum of the image error persists as an undesired, exponentially stable equilibrium for large image-to-pose weight ratios, with an interval-verified branch of such equilibria on the Case~1a benchmark of~\cite{colotti2024} (Section~\ref{sec:eq});
\item a polynomial characterization of the scalar weights that satisfy image-boundary and pose-descent rate conditions at a given state, used by an online selector (Section~\ref{sec:select});
\item an interval certificate of intersample visibility and terminal convergence for a prescribed three-phase weight schedule under a 20~ms hold, extended to a choice among weight routes, to a planar target and to bounded pose-estimation error with an explicit ultimate bound (Section~\ref{sec:cert});
\item a simulation study over 300 random starts and the certified border starts, under exact and realistic execution, comparing the schedule with six baselines, including a control barrier function quadratic program, and giving a state-based rule for designing the schedule (Section~\ref{sec:sim}).
\end{enumerate}

\section{Related Work}
\label{sec:related}
\emph{Hybrid and constrained visual servoing.} Besides decoupled and switched schemes~\cite{malis1999,corke2001,gans2007}, visibility has been handled through image-space path planning~\cite{mezouar2002}, navigation functions~\cite{cowan2002} and predictive control~\cite{allibert2010}, and prescribed-performance designs bound the image outputs by asymmetric time-varying constraints while converging in fixed or prescribed time~\cite{lin2025}. For mobile robots with a pan-tilt camera, paths can be planned around the regions from which not all feature points can be kept in view~\cite{ma2021fov}, and in eye-in-hand vision/force tasks, where the camera is close to the workpiece and the field of view is narrow, an array of targets keeps at least one fully visible and so enlarges the usable workspace~\cite{ahmadi2024}. Weighted sensor-based control fuses tasks and constraints in one law~\cite{kermorgant2011vis,kermorgant2011joint,kermorgant2014}, and the hybrid objective of~\cite{hafez2014} motivates the scalar controller studied here. Barrier constraints have been combined with image-based servoing for mobile manipulators with visibility, joint, velocity and uncertainty limits~\cite{heshmati2024}, and visibility barriers have been robustified against camera pose errors in supervised assembly~\cite{fernandez2025}. Robust barrier functions have been combined with predictive control to keep moving targets in view~\cite{jiang2025}, and barrier functions defined on image and depth data, with adaptive estimation of the camera parameters, handle uncalibrated cameras~\cite{zhao2025}. Differentiable optimization-based barriers~\cite{wei2024} and hierarchical predictive and barrier control~\cite{wang2026hierarchical} address physical occlusion, which is outside the scope of the present certificates; these concern image boundaries, positive depth and the pose chart.

\emph{Equilibria.} The local minima of IBVS were exhibited early~\cite{chaumette1998}. Colotti \emph{et al.} computed all stable and unstable equilibria of image-point IBVS for benchmark geometries~\cite{colotti2024}, and singularities of the perspective-four-point problem give another route to failure~\cite{pascual2021}. Here we examine how such equilibria behave when a pose term is added.

\emph{Sampled-data guarantees and interval verification.} Sampled-data barrier conditions account for held inputs~\cite{breeden2022}. Interval Taylor models and reachable-set overapproximations have been combined to construct safe controllers under measurement and actuation uncertainty~\cite{zhang2022interval}, and zero-order barrier conditions establish safety between updates from predicted constraint values~\cite{tan2025zero}. Predictive safety filters admit candidate actions that have a safe continuation~\cite{wabersich2021}, and control barrier function quadratic programs (CBF QPs) combine descent and safety constraints~\cite{ames2017}. Our use of interval arithmetic~\cite{moore2009} builds on this setting. The specific results are a verified undesired equilibrium branch of the scalar hybrid law and certificates for prescribed scalar-weight routes, including positive-width weight intervals and terminal convergence, on two target geometries.

\section{Model and Controller Analysis}
\subsection{Model and Hybrid Control Law}
\label{sec:model}
Let $Q_i$, $i=1,\dots,4$, be fixed landmarks expressed in the desired camera frame, $C$ the current camera center, and $R=\exp([r]_\times)$ the rotation from the current camera frame to the desired frame. The pose coordinates are $x=(C/\ell,r)$ with $\ell=1$~m and $\norm{r}<\pi$. The landmark coordinates in the current camera frame are $p_i=R^\top(Q_i-C)$, with depth $p_{iz}>0$. The normalized image features are $s_i=(p_{ix},p_{iy})/p_{iz}$, stacked into $s(x)$, and the image error is $e=s(x)-s(0)$ with Jacobian $J=D_xs$. Unless stated, the pose is known exactly and the camera is fully actuated.

With the invertible chart map $P(x)$, $\dot x=Pu$ for the camera twist $u$, and $\dot e=JPu$. Minimizing $\rho\norm{JPu+e}^2+\norm{Pu+x}^2$ over $u$ is therefore equivalent to minimizing $\rho\norm{Jv+e}^2+\norm{v+x}^2$ over the chart velocity $v=Pu$, which gives
\begin{equation}
v_\rho(x)=-(I+\rho J^\top J)^{-1}(x+\rho J^\top e),\qquad \rho\ge0.
\label{eq:vel}
\end{equation}
Here $\rho$ is the ratio of the squared multipliers of the image and pose residuals, and the gain is $\lambda=1$. For $\rho=0$ the law reduces to pose regulation, $v_0=-x$, and for $\rho\to\infty$ it approaches IBVS. With state-dependent weights, \eqref{eq:vel} differs in general from a gradient flow of a state-weighted objective.

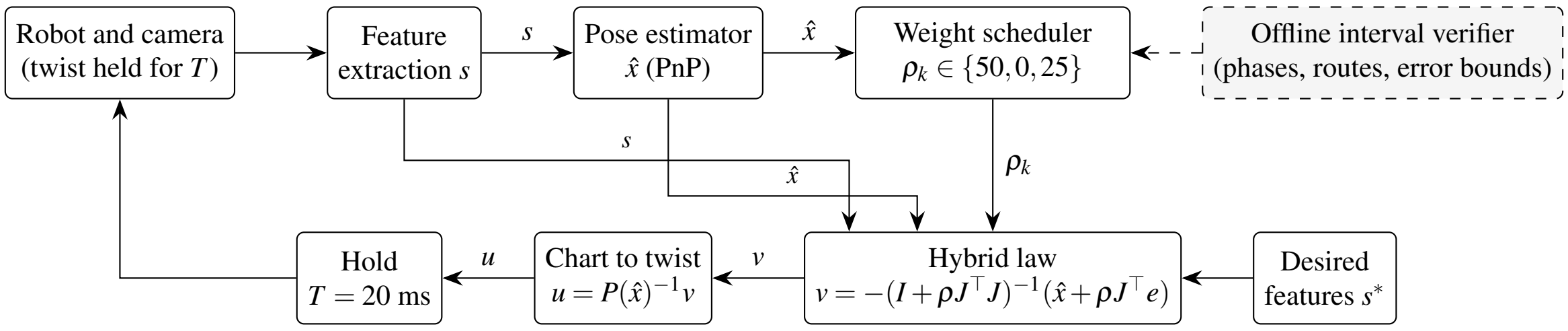
\begin{figure*}[!t]
\centering
\begin{tikzpicture}[font=\footnotesize,>={Stealth[length=2mm]},
  blk/.style={draw,rounded corners=2pt,align=center,minimum height=9mm,inner sep=3pt,fill=white}]
\node[blk] (cam) {Robot and camera\\ (twist held for $T$)};
\node[blk,right=9mm of cam] (feat) {Feature\\ extraction $s$};
\node[blk,right=9mm of feat] (est) {Pose estimator\\ $\hat x$ (PnP)};
\node[blk,right=9mm of est,minimum width=27mm] (sched) {Weight scheduler\\ $\rho_k\in\{50,0,25\}$};
\node[blk,below=13mm of sched,minimum width=27mm] (law) {Hybrid law\\ $v=-(I+\rho J^\top J)^{-1}(\hat x+\rho J^\top e)$};
\node[blk,left=9mm of law] (map) {Chart to twist\\ $u=P(\hat x)^{-1}v$};
\node[blk,left=9mm of map] (zoh) {Hold\\ $T=20$~ms};
\node[blk,dashed,right=7mm of sched,fill=gray!8] (ver) {Offline interval verifier\\ (phases, routes, error bounds)};
\node[blk,right=7mm of law] (des) {Desired\\ features $s^\ast$};
\coordinate (in1) at ($(law.north west)!0.12!(law.north east)$);
\coordinate (in2) at ($(law.north west)!0.30!(law.north east)$);
\draw[->] (cam) -- (feat);
\draw[->] (feat) -- node[above]{$s$} (est);
\draw[->] (est) -- node[above]{$\hat x$} (sched);
\draw[->] (feat.south) |- ($(in1)+(0,7mm)$) node[pos=.75,above,font=\scriptsize]{$s$} -- (in1);
\draw[->] (est.south) |- ($(in2)+(0,3.5mm)$) node[pos=.75,above,font=\scriptsize]{$\hat x$} -- (in2);
\draw[->] (sched) -- node[right]{$\rho_k$} (law);
\draw[->] (des) -- (law);
\draw[->] (law) -- node[above]{$v$} (map);
\draw[->] (map) -- node[above]{$u$} (zoh);
\draw[->] (zoh.west) -| (cam.south);
\draw[->,dashed] (ver) -- (sched);
\end{tikzpicture}
\caption{Closed loop of the weighted hybrid visual servoing (WHVS) scheme. The scheduler selects $\rho=50$ until the radial path to the goal is visible, then $\rho=0$ until $\norm{x}\le0.06$, then $\rho=25$; the offline interval verifier certifies the resulting held motion. In the certificates, $\hat x=x$ and the chart velocity is held; the simulation study also uses the twist hold and an estimated pose.}
\label{fig:scheme}
\end{figure*}

\emph{Sampled-data execution.} The controller updates every $T=20$~ms and holds the chart velocity, so $x(t_k+t)=x_k+t\,v_k$ for $0\le t\le T$. With $\rho=0$ this gives the exact contraction $x_{k+1}=0.98\,x_k$. The image half-widths are $(0.8,0.7)$ in normalized coordinates, and the signed image margins are the distances of the features to these bounds. Fig.~\ref{fig:scheme} shows the closed loop.

\subsection{An Undesired Stable Equilibrium}
\label{sec:eq}
Let $E=\norm{e}^2/2$, so that $\nabla E=J^\top e$, and let $\epsilon=1/\rho$. Then $v_\rho=-\rho M^{-1}(\nabla E+\epsilon x)$ with $M=I+\rho J^\top J\succ0$, and the fixed-weight equilibria solve $\nabla E+\epsilon x=0$.
\begin{proposition}
\label{prop:persist}
Let $x_0\ne0$ be a stationary point of $E$ strictly inside the visible positive-depth chart, with $H_0=\nabla^2E(x_0)\succ0$. For sufficiently small $\epsilon>0$ there is a nearby visible equilibrium of~\eqref{eq:vel} that is exponentially stable, with $x_\epsilon=x_0-\epsilon H_0^{-1}x_0+O(\epsilon^2)$.
\end{proposition}
\begin{proof}
Apply the implicit function theorem to $F(x,\epsilon)=\nabla E(x)+\epsilon x=0$ at $(x_0,0)$, where $D_xF=H_0$ is invertible. By continuity, $H_\epsilon=\nabla^2E(x_\epsilon)+\epsilon I\succ0$, the goal error stays nonzero, and strict visibility and positive depth persist. The linearization of~\eqref{eq:vel} at the equilibrium is $-\rho M^{-1}H_\epsilon$, which is similar to the symmetric negative-definite matrix $-\rho M^{-1/2}H_\epsilon M^{-1/2}$.
\end{proof}

\begin{figure}[!t]
\centering\includegraphics[width=0.92\columnwidth]{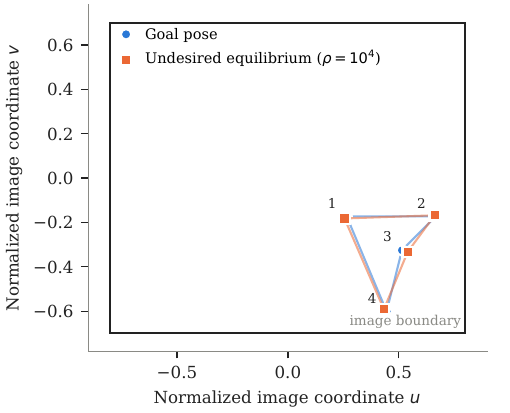}
\caption{Image projections of the Case~1a landmarks at the goal and at the undesired equilibrium for $\rho=10^4$. The two sets nearly coincide, although the equilibrium is 2.765~m and $61.75^\circ$ from the goal.}
\label{fig:eq}
\end{figure}

We apply this to Case~1a of~\cite{colotti2024}, whose landmark rows in the desired camera frame are $(0.66,-0.43,2.49)$, $(1.66,-0.43,2.49)$, $(1.28,-0.81,2.49)$ and $(0.97,-1.31,2.18)$~m. At $\rho=10^4$ the undesired equilibrium has translation error 2.765~m, rotation error $61.75^\circ$, minimum depth 1.7855~m and minimum image margin 0.1087. Its image projections nearly coincide with those of the goal (Fig.~\ref{fig:eq}), which is why the image error alone cannot reveal it. Twenty-four numerical perturbations converged to it. An interval Krawczyk inclusion~\cite{moore2009} verifies a locally unique root, and interval $LDL^\top$ pivots establish positive definiteness of the Hessian. Twenty verified parameter segments cover $\epsilon\in[1.0000,1.0400]\times10^{-4}$, that is, $\rho$ from about 9,615 to 10,000, linked by independently certified shared endpoint roots, with stability throughout. Further roots were certified individually down to about $\rho=4500$; the branch between them and the weight at which it disappears were not certified.

\subsection{Scalar Feasibility and Online Selection}
\label{sec:select}
For each signed image margin $h_j=\beta_j\pm s_j$, where $\beta_j$ is the corresponding half-width, impose $Dh_j(x)v\ge-5h_j$, and impose the descent condition $-x^\top v\ge0.2\norm{x}^2$. Collecting these as $Av\ge b$, and since $\det M>0$ for $\rho\ge0$,
\begin{equation}
 Av_\rho\ge b
 \;\Longleftrightarrow\;
 -A\operatorname{adj}(M)(x+\rho J^\top e)-b\det M\ge0.
 \label{eq:poly}
\end{equation}
Each entry of $\operatorname{adj}(M)$ has degree at most five in $\rho$ and $\det M$ has degree six, so the feasible weights form a finite union of intervals. The implementation partitions $\rho$ at numerically computed real roots, checks the signs, and rechecks each candidate against the original constraints.

The online selector tests a capped preference derived from the adaptive weighting of~\cite{hafez2014}, then searches the feasible intervals for the weight closest to it in $\log(1+\rho)$. With $c=C/\ell$, $a=c_0/\norm{c_0}$, the minimum boundary distance $d_{\rm img}(x)=\min_i\{0.8-|u_i|,\,0.7-|v_i|\}$ and the path deviation $d_{\rm path}(x)=\norm{(I-aa^\top)c}$, the preference is
\begin{equation}
\rho_{\rm pref}=\min\Bigl\{\rho_{\max},\ \Bigl(\tfrac{\sigma_p}{\sigma_i}\Bigr)^{2}
\exp\Bigl(\tfrac{d_{\rm path}^2}{\sigma_p^2}-\tfrac{d_{\rm img}^2}{\sigma_i^2}\Bigr)\Bigr\},
\label{eq:pref}
\end{equation}
with $\sigma_i=0.025$ (normalized image units), $\sigma_p=0.05$ and cap $\rho_{\max}$; the exponent is clipped below at $-700$ to prevent underflow. When no candidate passes, an optional QP projects the preferred velocity onto $Av\ge b$.

For the two original failure starts (starts~8 and~9), the feasible sets over $\rho\in[0,10^4]$ are $[25.41,715.97]$ and $[34.11,569.77]$; a floating-point audit with an inter-grid derivative bound identifies the same excluding image constraint for all $\rho\le25$. Table~\ref{tab:select} reports simulations (exact state, 20~ms hold, 18~s horizon, goal test $\norm{x}<10^{-4}$, ten visibility checks per hold) on two sets. The primary set has 24 new visible starts, half on rays from the goal and half from the undesired equilibrium, with four starts per family at each of the image margins 0.0005, 0.005 and 0.025. The targeted set has eight perturbations of the two failure starts. A fixed weight of 25 already solves the primary set, so the selector's benefit appears only on the targeted starts. With cap 25, no weight was feasible at the first update of any targeted run; the QP fallback recovered all eight with 33 fallback updates. The worst sampled margins on the targeted successes were 0.00135 (cap 50) and 0.00067 (cap 25 with fallback).

\begin{table}[!t]
\centering
\caption{Goal attainment with positive visibility margins at monitored times (simulation, exact state).}
\label{tab:select}
\small
\begin{tabular}{lcc}
\toprule
Controller & Primary set & Targeted set\\
\midrule
Selector, cap 25 & 24/24 & 0/8$^{a}$\\
Selector, cap 50 & 24/24 & 8/8\\
Selector plus QP, cap 25 & 24/24 & 8/8\\
Selector, cap 10,000 & 24/24 & ---\\
Fixed ratio 25 & 24/24 & 4/8\\
Fixed ratio 10,000 & 12/24$^{b}$ & 0/8$^{b}$\\
Adaptive baseline~\cite{hafez2014} & 15/24 & 0/8\\
\bottomrule
\end{tabular}\\[2pt]
\footnotesize $^{a}$No feasible weight at the first update. $^{b}$Failures remain within $2.5\times10^{-7}$ of the undesired equilibrium.
\end{table}

 These sets exercise boundary cases and do not estimate success rates. The selector is not certified; Section~\ref{sec:limits} states what a certificate would require.

\section{Certified Visibility and Convergence}
\label{sec:cert}
\subsection{Certificate for a prescribed schedule}
For exact feedback and the 20~ms hold, the certified policy uses the ratio sequence $50\to0\to25$, with~\eqref{eq:vel} recomputed at every update.

\emph{Phase 1.} Use $\rho=50$ for 22 or 27 updates, depending on the start. For a box $X$ centered at $c$, interval differentiation and a validated linear solve enclose $Dv_{50}(X)$, and the held state obeys the mean-value enclosure
\[
x+t v_{50}(x)\in c+t v_{50}(c)+(I+t\,Dv_{50}(X))(X-c)
\]
for $0\le t\le0.02$.
The endpoint enclosure propagates the box, and subdivision of the hold verifies visibility, positive depth and chart validity at every intermediate time.

\emph{Phase 2.} With $\rho=0$, $v_0=-x$ contracts the pose by the exact factor 0.98 along rays to the goal. The verifier checks visibility over every radial scaling in $[0,1]$ of the whole Phase~1 endpoint box, which certifies the held motion directly, until $\norm{x}\le0.06$.

\emph{Phase 3.} In the ball $\norm{x}\le0.06$, analytic camera-geometry bounds evaluated in interval arithmetic give a Lipschitz constant $K<11.36$ for $J$, positive depth, and projection-plane margins above 0.0036. Writing $e=Jx+d$ with $\norm{d}\le K\norm{x}^2/2$ gives $v_\rho=-x-\rho M^{-1}J^\top d$, and $\norm{\rho M^{-1}J^\top}\le\sqrt{\rho}/2$ yields $v_{25}=-x+w$ with $\norm{w}\le\frac{5}{2}\cdot\frac{K}{2}\cdot0.06\norm{x}\le0.852\norm{x}$. Hence $\norm{x+t v_{25}(x)}\le(1-0.148t)\norm{x}$ for $0\le t\le0.02$: the ball is invariant throughout each hold and the contraction factor per update is at most 0.99704.

\begin{figure}[!t]
\centering\includegraphics[width=0.95\columnwidth]{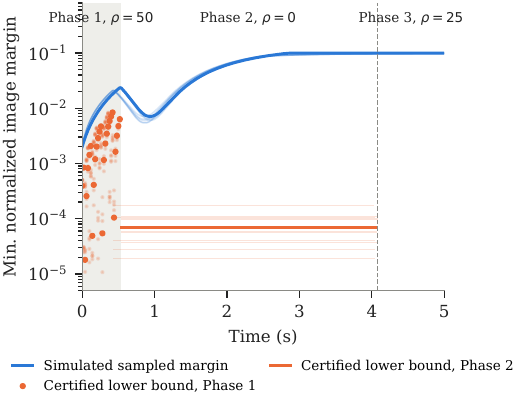}
\caption{Minimum normalized image margin for the ten certified Case~1a starts (one highlighted). Lines: margins sampled along the trajectory from each box center. Dots: certified lower bound per Phase~1 hold. Horizontal segments: certified bound over the radial phase. After the dashed line the certified margin exceeds 0.0036.}
\label{fig:cert}
\end{figure}

The certificate covers both failure starts and eight nearby poses, each in a box of coordinate half-width $10^{-7}$. Every trajectory enters the terminal ball within 4.02--4.08~s with a strictly positive image margin throughout, above $1.07\times10^{-5}$ before the terminal phase. During Phase~1 the box grows by a factor of 7.3 to 11.1, whereas the certified margin bounds lie up to two orders of magnitude below the sampled margins (Fig.~\ref{fig:cert}); most of the conservatism therefore comes from the intersample margin enclosure rather than from box growth. Table~\ref{tab:certs} summarizes all certificates.

\begin{table*}[!t]
\centering
\caption{Summary of the interval certificates (exact state unless stated; 20~ms hold).}
\label{tab:certs}
\small
\begin{tabular}{@{}>{\raggedright\arraybackslash}p{3.3cm}>{\raggedright\arraybackslash}p{1.7cm}>{\raggedright\arraybackslash}p{1.4cm}>{\raggedright\arraybackslash}p{5.0cm}>{\raggedright\arraybackslash}p{1.6cm}>{\raggedright\arraybackslash}p{2.0cm}@{}}
\toprule
Certificate & Starts & Box half-width & Admitted weights before the radial phase & Terminal entry (s) & Min.\ preterminal margin\\
\midrule
Case 1a schedule & 10 & $10^{-7}$ & $\rho=50$ for 22 or 27 updates & 4.02--4.08 & $1.07\times10^{-5}$\\
Case 1a routes & 1 (10 routes) & $10^{-6}$ & e.g.\ $[35,35.01]$; $[36,36.001]$ or $[40,40.001]$ for 26 updates & $\le4.06$ & $>0$\\
Planar routes & 4 (12 routes) & $10^{-6}$ & $[35,35.001]$, $[40,40.001]$ or $[49.999,50]$ & 3.98--4.22 & $1.49\times10^{-5}$\\
Bounded error & 2 routes & $10^{-6}$ & Route intervals around 36 (Case 1a) and 35 (planar); errors of Section~\ref{sec:error} & 4.02--4.04 & $>0$\\
\bottomrule
\end{tabular}
\end{table*}

\begin{figure*}[!t]
\centering\includegraphics[width=0.93\textwidth]{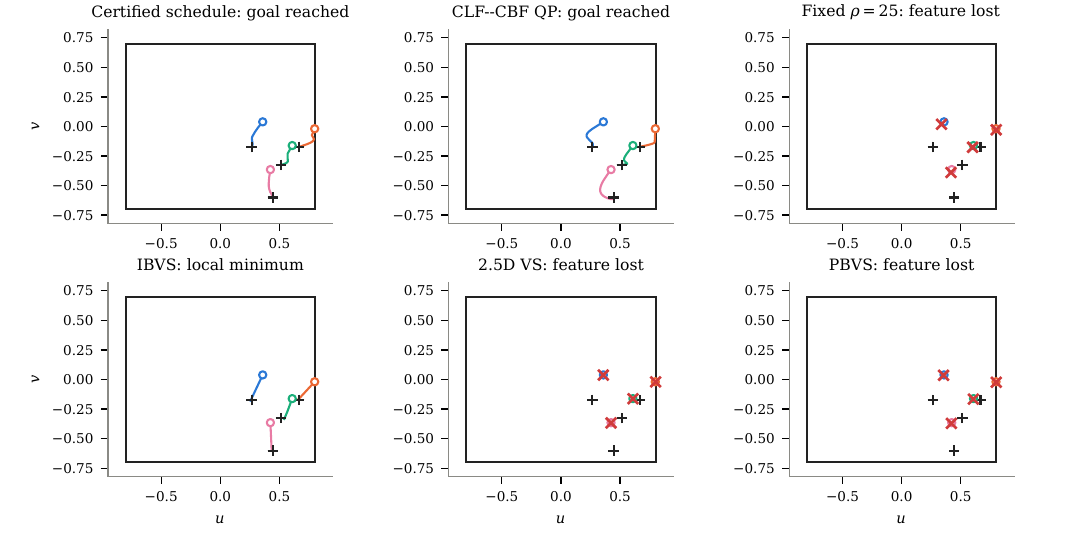}
\caption{Image trajectories from Case~1a border start~9 (twist hold, one-update delay). Circles: initial features; plus signs: desired features; crosses: features at visibility loss. The rectangle is the image boundary.}
\label{fig:imgtraj}
\end{figure*}

\subsection{Route choice and transfer to a planar target}
\label{sec:routes}
For failure start~9, ten routes were verified from one initial box of half-width $10^{-6}$. Each route assigns a weight interval to each update of its initial phase; interval propagation encloses the held trajectory and the next pose for every combination of pose and admitted weight, and the remaining phases use the certified radial and terminal policies. The controller may select any certified route at the first update and then any weight in that route's current interval; the proof covers every such sequence by induction over the successor boxes. One route admits $[35,35.01]$ at the first update; two others admit $[36,36.001]$ or $[40,40.001]$ at each of 26 updates. All ten enter the terminal ball within 4.06~s. Switching routes later, or using weights in the gaps between intervals, would need separate successor-containment checks.

The same verification was applied to four coplanar landmarks at $(\pm0.55,\pm0.40,2.40)$~m, with the terminal bounds recomputed. Starts were screened to exercise visibility: with a fixed seed, a random pose was translated along a camera-plane axis to place one feature at margin 0.002, and a draw was kept only if direct radial contraction was predicted to leave the image and several weighted continuations existed. The first four of 97 qualifying draws were kept. For each, the intervals $[35,35.001]$, $[40,40.001]$ and $[49.999,50]$ were admitted at every update of the initial phase; all 12 routes certified, with terminal entry in 3.98--4.22~s and preterminal margin above $1.49\times10^{-5}$. In contrast, interval projection of the pose-only motion $x_k=0.98^kx_0$ gave a negative upper bound on the minimum margin at some update from each start, so pose regulation provably loses a feature there.

\subsection{Robustness to bounded pose-estimation error}
\label{sec:error}
On the Case~1a start~9 route (interval around 36) and planar start~0 route (around 35), the controller evaluates~\eqref{eq:vel} at $y_k=x_k+d_k$, where $d_k$ is an additive chart error whose components vary arbitrarily within their bounds. In the initial phase, derivatives are evaluated over the enlarged set of estimates and the true held trajectory includes the term $t\,D_xv\,d_k$. In the radial phase $x_{k+1}=0.98x_k-0.02d_k$, so the deviation from the ideal radial path stays in the error box. In the terminal phase, with $\norm{d_k}\le E=\sqrt6\,\delta$ for componentwise bound $\delta$,
\[
 \norm{x_{k+1}}\le0.99704\norm{x_k}+0.03704\,E .
\]
If the route enters the ball of radius $0.06-E$ and $0.03704E/0.00296\le0.06-E$, that ball is invariant and $\limsup\norm{x_k}\le12.51E$. This holds for all $E\le4.4\times10^{-3}$, so the terminal phase does not limit the admissible error. Table~\ref{tab:error} lists the largest componentwise bounds verified over the full routes, with terminal entry at 4.04 and 4.02~s.

\begin{table}[!t]
\centering
\caption{Largest tested componentwise error bounds verified over the full routes; the ultimate bound is $12.51\sqrt6\,\delta$.}
\label{tab:error}
\small
\begin{tabular}{lccc}
\toprule
Route & Transl.\ (m) & Rot.\ (rad) & Ultimate bound\\
\midrule
Case 1a, start 9 & $4\times10^{-7}$ & $4\times10^{-7}$ & $1.227\times10^{-5}$\\
Planar, start 0 & $2\times10^{-6}$ & $2\times10^{-6}$ & $6.131\times10^{-5}$\\
\bottomrule
\end{tabular}
\end{table}

 The next tested levels exceeded what the interval linear solver could verify, so the near-border initial and radial phases limit the admissible error. In 120 seeded simulations with constant or redrawn error signs, neither route lost sampled visibility for errors up to $10^{-3}$~m and rad; at $10^{-2}$, two of 12 Case~1a runs and none of 12 planar runs did.

\section{Simulation Study}
\label{sec:sim}
This section evaluates the scheme beyond the certified sets, under conditions the certificates do not cover, and against standard schemes. All results are from simulation; no hardware experiment is reported.

\subsection{Setup}
\begin{table*}[!t]
\centering
\caption{Successful runs (exact model / realistic model). Random: 150 starts per geometry. Border: certified starts at image margin 0.002.}
\label{tab:sim}
\small
\begin{tabular}{lcccc}
\toprule
Controller & Case 1a, random & Planar, random & Case 1a, border & Planar, border\\
\midrule
WHVS, state-based schedule & 150 / 150 & 150 / 150 & 10 / 10 & 4 / 4\\
Certified weight sequences & --- & --- & 10 / 10 & 4 / 4\\
Fixed ratio $\rho=25$ & 150 / 150 & 150 / 150 & 5 / 5 & 4 / 4\\
IBVS & 144$^{a}$ / 143$^{a}$ & 150 / 150 & 0$^{a}$ / 0$^{a}$ & 4 / 4\\
PBVS & 135 / 134 & 149 / 149 & 0 / 0 & 0 / 0\\
2.5D VS~\cite{malis1999} & 145 / 145 & 150 / 150 & 0 / 0 & 4 / 4\\
Switched IBVS/PBVS~\cite{gans2007} & 135 / 134 & 149 / 149 & 0 / 0 & 0 / 0\\
CLF--CBF QP, buffer 0.001 & 150 / 150 & 150 / 150 & 10 / 0 & 4 / 4\\
CLF--CBF QP, buffer 0.005 & 150 / 150 & 150 / 150 & 10 / 10 & 4 / 4\\
\bottomrule
\end{tabular}\\[2pt]
\footnotesize $^{a}$All IBVS failures converge to an undesired equilibrium; every other failure is a loss of visibility.
\end{table*}

\begin{figure*}[!t]
\centering\includegraphics[width=0.92\textwidth]{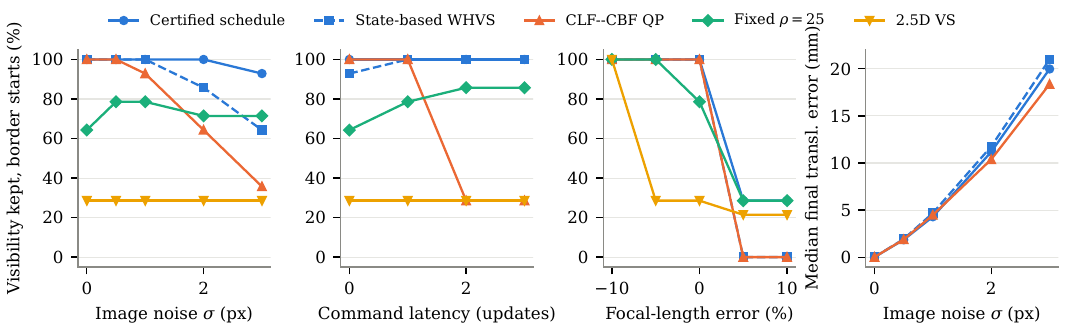}
\caption{Robustness on the 14 border starts: percentage of runs keeping every feature visible for 12~s against image noise, latency and focal-length error, and median final translation error against noise. Default: 0.5~pixel noise, one-update delay, exact intrinsics. QP: buffer 0.005; state-based WHVS: $\mu=0.005$.}
\label{fig:robust}
\end{figure*}

\emph{State-based schedule.} For general starts, the schedule uses a state-based switching rule: $\rho=50$ until the straight radial path to the goal keeps every feature at margin at least $\mu$ (checked at 41 scalings), then $\rho=0$ until $\norm{x}\le0.06$, then $\rho=25$; phases never revert. With $\mu=0.002$, the rule switched one update earlier than the certified sequences on the ten Case~1a border starts. Because Phase~2 of the certificate already checks visibility over every radial scaling of a box, the same interval test can certify each switching decision online. A schedule for a new target is thus designed by choosing a first-phase weight, switching on a certified radial test, and recomputing the terminal constants.

\emph{Baselines.} All controllers use $\lambda=1$ and the 20~ms update: the state-based schedule (WHVS); fixed $\rho=25$; IBVS, $u=-L^{+}(s-s^\ast)$ with depths from the pose; PBVS, $v=-x$; 2.5D visual servoing~\cite{malis1999}; switched IBVS/PBVS after~\cite{gans2007}, starting with PBVS and switching when the inactive error exceeds 1.25 times its value at the last switch; and a CLF--CBF QP~\cite{ames2017} that minimizes $\norm{v+x}^2+100\delta^2$ subject to $\dot h_j+5h_j\ge0$ and $x^\top v\le-0.2\norm{x}^2+\delta$, $\delta\ge0$, with each margin reduced by a buffer of 0.001 or 0.005.

\emph{Starts and execution.} For each geometry, 150 random visible starts were drawn with a fixed seed (translation norm uniform in $[0.2,3]$~m, rotation angle uniform in $[0^\circ,90^\circ]$, depths above 0.1~m), stratified into 50 per initial margin in $[0.002,0.01)$, $[0.01,0.05)$ and $[0.05,\infty)$. The 14 certified starts are reported as border starts. The \emph{exact} model is that of the certificates (18~s horizon; success when $\norm{x}<10^{-4}$ with every feature visible at ten checks per hold). The \emph{realistic} model holds the camera twist $u=P(x)^{-1}v$, integrated exactly on $SE(3)$, adds 0.5~pixel Gaussian image noise (800-pixel focal length), estimates the pose by Gauss--Newton PnP, and applies each command one update late; a run succeeds if every feature stays visible for 12~s and the final normalized error is below 0.01.

\subsection{Representative runs}
\begin{figure}[!t]
\centering\includegraphics[width=0.9\columnwidth]{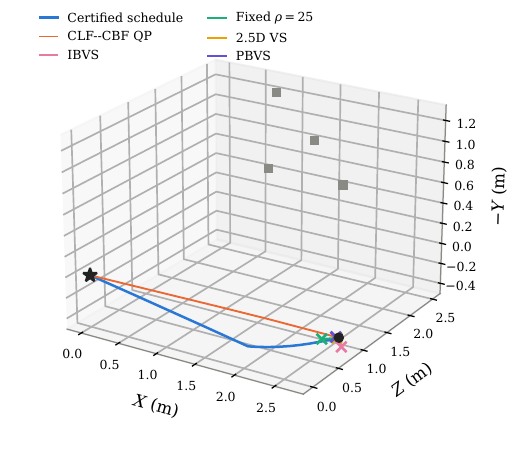}
\caption{Camera-center trajectories from Case~1a border start~9 in the desired camera frame. Dot: initial position; star: goal; squares: landmarks; crosses: end of runs that lost visibility.}
\label{fig:cam3d}
\end{figure}
\begin{figure}[!t]
\centering\includegraphics[width=0.95\columnwidth]{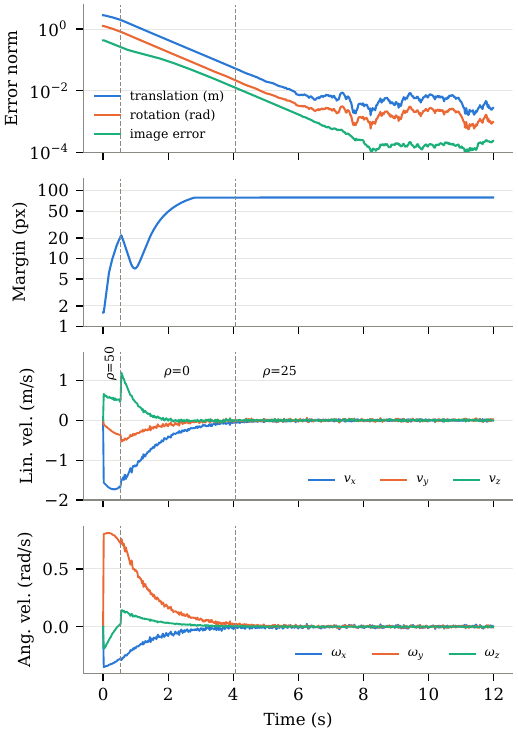}
\caption{Certified schedule from Case~1a border start~9 under realistic execution (0.5~pixel noise, PnP pose, twist hold, one-update delay): error norms, minimum image margin, and linear and angular velocities. Dashed lines mark the phase switches.}
\label{fig:timehist}
\end{figure}

Fig.~\ref{fig:imgtraj} shows Case~1a border start~9. The certified schedule first moves the feature at the right border inward and then lets the features converge almost straight to their goals. Fixed $\rho=25$ loses that feature after 0.11~s, PBVS and 2.5D after 0.03~s, and IBVS stops at the undesired equilibrium of Section~\ref{sec:eq}. The QP with buffer 0.005 also reaches the goal, with a smaller minimum margin (0.8 against 1.6~pixels) and a slightly shorter camera path (2.80 against 2.91~m; Fig.~\ref{fig:cam3d}), since the first phase turns the camera before the radial approach.

 From planar border start~0, IBVS, 2.5D, the fixed ratio, the QP and the schedule all reach the goal, while PBVS and the switched scheme lose a feature within 0.03~s.

Fig.~\ref{fig:timehist} gives the time histories under realistic execution. The first phase lasts 0.54~s, during which the minimum margin rises from 1.6 to about 20~pixels; it dips to about 7~pixels early in the radial phase and settles near 79~pixels. Errors decrease exponentially at the rate set by the unit gain, and the phases occur at the same times as with exact feedback. The steady-state error, about 4.7~mm and $0.10^\circ$, is set by the noise of the pose estimate. The twist jumps by 0.74~m/s and 0.12~rad/s at the first switch, whereas the switch into the terminal phase is smooth because both laws are close to $-x$ near the goal.

\subsection{Statistical comparison}
Table~\ref{tab:sim} gives the outcomes. Random starts rarely stress visibility: the schedule, the fixed ratio and both QPs always succeed, while PBVS and the switched scheme lose features from 15 Case~1a starts, mostly at small initial margins. The border starts separate the methods. The certified sequences, the state-based schedule and the QP with the larger buffer succeed from all 14 under both models; the fixed ratio succeeds from five of ten Case~1a border starts, PBVS, 2.5D and the switched scheme lose features from all of them, and IBVS converges to the undesired equilibrium. The QP with buffer 0.001 (0.8~pixel) loses all ten Case~1a border starts under realistic execution because the buffer is close to the image noise; it must be tuned to the sensing noise, whereas the schedule needed no such tuning.

On the Case~1a random starts with exact execution, the median time to $\norm{x}<0.01$ was 4.98~s for the schedule and 4.91--4.99~s for the other successful methods, and the median camera path was 1.37~m, against 1.55~m for IBVS, 1.45~m for 2.5D and 1.30~m for PBVS when it succeeded. Under realistic execution, the median final error was $2.2$--$2.6\times10^{-3}$ for every successful method, the noise floor of the pose estimate, so the scheme adds no accuracy cost. On the certified Case~1a and planar centers, median Python computation times per update were 72--73~$\mu$s for the schedule and 81--82~$\mu$s for the QP. The two controllers perform alike in simulation; the difference is what can be proven. The scheduled law is smooth in the state for each weight, which the mean-value enclosures exploit, whereas the QP solution map is piecewise and changes with the active set, and no certified region was computed for it.

\subsection{Robustness to noise, latency and calibration}
Fig.~\ref{fig:robust} varies one condition at a time from the realistic model on the 14 border starts. On 30 random starts, every method kept visibility in at least 27 runs under every condition.

\emph{Noise and latency.} The certified schedule kept visibility from all 14 border starts up to 2~pixels of noise and from 13 at 3~pixels, against 9 and 5 for the QP and 12 and 9 for the state-based rule, whose noisy radial test can trigger the switch early. The final error grows about linearly with the noise, from 1.9 to about 20~mm, alike for all methods. With delays up to three updates (60~ms) the certified schedule kept every border start and the state-based rule 13 or 14, whereas the QP lost the ten Case~1a border starts from two updates on.

\emph{Calibration.} A focal length assumed 5 or 10\% too short made the features appear farther out, and the schedule, the QP and the fixed ratio kept visibility from all border starts. Assumed too long, the features appear about 30~pixels farther from the border than they are, and every method lost the Case~1a border starts, the certified schedule included. Target-model errors of 2 and 5~mm per landmark coordinate left 13 and 8 border starts visible for the schedule, 9 and 7 for the QP and 10 and 9 for the fixed ratio. Starts within 2~pixels of the border thus require calibration accuracy comparable to that margin, for every method.

\subsection{Hold model, sensitivity and neighborhood}
Re-executing the 14 certified sequences with the camera twist held, instead of the chart velocity, changed the minimum sampled margin by less than 0.002~pixel. For the state-based rule, $\mu=0.002$ caused one grazing loss (0.07~pixel) under the twist hold, whereas with $\mu=0.005$ or 0.01 all 314 starts succeeded under both the twist hold and the realistic model; we recommend $\mu\ge0.005$. Table~\ref{tab:sens} varies the hold period and the first-phase weight under the exact model. The schedule succeeded from all starts for holds up to 60~ms, whereas the QP with buffer 0.001 kept only four of the 14 border starts at 40 and 60~ms,

\begin{table}[!t]
\centering
\caption{Sensitivity (exact model): successful runs from 300 random / 14 border starts.}
\label{tab:sens}
\small
\begin{tabular}{lcc}
\toprule
Setting & WHVS & QP, buffer 0.001\\
\midrule
Hold period 10 / 20~ms & 300 / 14 & 300 / 14\\
Hold period 40 / 60~ms & 300 / 14 & 300 / 4\\
First-phase $\rho=25$ & 300 / 9 & ---\\
First-phase $\rho=50$ or 100 & 300 / 14 & ---\\
\bottomrule
\end{tabular}
\end{table}

 where its continuous-time barrier condition no longer anticipates the intersample motion. A first-phase weight of 25 failed from the same five Case~1a border starts as the fixed ratio, whereas 50 and 100 succeeded, in agreement with the certified route intervals, which all lie at or above 35. Finally, perturbing each border start uniformly by up to $\pm10^{-4}$, $\pm10^{-3}$, $\pm10^{-2}$ and $\pm5\times10^{-2}$ in every coordinate (20 visible samples per level) gave 1,120 successful runs under the exact model, so the region of sampled success is at least four orders of magnitude wider than the certified boxes. These samples are not a certificate.

\section{Limitations}
\label{sec:limits}
\emph{Size of the certified sets.} The certified boxes have half-widths of $10^{-7}$ to $10^{-6}$, the verified error levels are of the same order, and the preterminal margins of about $10^{-5}$ correspond to roughly 0.01~pixel. The certificates therefore establish the mechanism (held weights that keep every feature visible from starts at the image border) rather than a practical tolerance. Since the margin enclosure dominates the conservatism, tighter intersample enclosures, such as Taylor-model or preconditioned mean-value forms, and certification against a positive required margin are the natural extensions.

\emph{Hold, sensing and calibration.} The certificates assume a held chart velocity, exact pose feedback (apart from Section~\ref{sec:error}), exact intrinsics, ideal actuation and no occlusion. The twist hold, noise, latency and calibration error were tested in simulation only; a certificate for the twist hold would integrate the exponential map over the hold. A measurement and replay protocol for a real camera and pose estimator is provided with the code; measured results are not part of this paper. The phase switches produce velocity jumps, which blending over a few updates would remove if included in the certificate.

\emph{Online selection and scope.} Certifying the selector would require verifying the held motion of each accepted weight, requiring its endpoint to lie in a certified successor set, and falling back to the scheduled weight otherwise; the univariate roots of~\eqref{eq:poly} can be isolated with Sturm sequences in interval arithmetic. The equilibrium analysis covers one benchmark geometry, and the certificates cover two geometries and the starts reported here.

\section{Conclusion}
\label{sec:concl}
A positive pose weight does not by itself remove the undesired equilibria of IBVS: on the Case~1a benchmark, a connected branch of exponentially stable undesired equilibria was verified for large image-to-pose weight ratios. For the scalar-weighted hybrid law executed with a 20~ms hold, interval propagation certified that prescribed weight schedules, and a choice among weight routes, keep every feature inside the image throughout each hold and reach a contracting terminal ball, on two target geometries and from starts at the image border. The terminal phase tolerates bounded pose-estimation error with an explicit ultimate bound. In simulation, the certified sequences and a state-based schedule kept every feature in view under a held twist, image noise, estimated pose and latency, where pose-based, 2.5D and switched baselines did not. Enlarging the certified sets, certifying the twist hold and online selection, and hardware validation are the next steps.

\section*{Acknowledgment}
The authors used ChatGPT (OpenAI) to improve the language and proofread the draft of the initial manuscript. Claude Opus 5.5 (Anthropic) was used to implement and run the benchmark code and the simulation study. The authors reviewed and verified all AI-generated content and code and take full responsibility for this article.

\section*{Declarations}
\subsection*{Competing Interests}
The authors declare that they have no competing financial or personal interests that could have influenced the work reported in this article.

\subsection*{Author Contributions}
A. H. Abdul Hafez contributed to conceptualization, methodology, theoretical analysis, and preparation of the original manuscript. Saed Alqaraleh contributed to the investigation, validation, interpretation of the results, and review and editing of the manuscript. Both authors reviewed and approved the final manuscript.

\subsection*{Funding}
This work was supported by the Deanship of Scientific Research, Vice Presidency for Graduate Studies and Scientific Research, King Faisal University, Saudi Arabia.

\section*{Data and Code Availability}
The interval-verification scripts, certificate records, simulation code and the estimator measurement and replay protocol will be made available in a public repository with an archived DOI upon acceptance.

{\small
\bibliographystyle{IEEEtran}
\bibliography{refs}
}

\end{document}